\documentclass[cameraready]{Interspeech27}

\title{SPAR: Selective and Proactive RAG for Low-Latency Streaming SpeechLLMs}

\author[affiliation={1}, equalcontribution]{Mahmoud}{Al Ismail}
\author[affiliation={2}, equalcontribution]{Yangyang R.}{Xia}

\address{
    $^1$ Deepgram
    $^2$ Independent Researcher
}

\email{mahmoud.alismail@deepgram.com, yangyanx@alumni.cmu.edu}

\keywords{speech language models, retrieval-augmented generation, low-latency inference, tool use, voice agents}

\newcommand{\wait}{\texttt{<wait>}}

\usepackage{comment}
\usepackage{multirow}
\newif\ifincludeappendix
\includeappendixfalse

\begin{document}

\maketitle
\hypersetup{pdfauthor={Mahmoud Al Ismail, Yangyang R. Xia}}

\begin{abstract}
Retrieval-augmented generation (RAG) extends the factual reach of speech language models (SpeechLLMs). Recent speech RAG systems search while the user is speaking but always wait for the result, adding latency even when the model could answer correctly from parametric knowledge. We propose SPAR, a framework that fine-tunes a streaming SpeechLLM for selective and proactive RAG. While the user is speaking, the model initiates retrieval as soon as the partial question is specific enough (proactive). It then drafts an answer and judges whether it can be trusted, waiting for the retrieved passages only when its own knowledge falls short (selective). On two spoken QA datasets, SPAR matches the accuracy of streaming baselines that always retrieve, proactively or at the end of the question, while answering 19--34\% of questions without waiting for retrieval. With 3 s of added search latency, it lowers mean time to first token by up to 1.15 s.%
\ifcameraready\footnote{Code and model weights will be released at \url{https://github.com/mahmoudalismail/SPAR}.}\else\footnote{Code and model weights will be released upon acceptance.}\fi

\end{abstract}

\section{Introduction}
\label{sec:intro}

Speech language models (SpeechLLMs) process and generate spoken language
end to end~\cite{xie2024miniomni,qwen25omni,kimiaudio}. Their factual
knowledge is fixed in the parameters of the backbone LLM and misses rare or
recent information. Retrieval-augmented generation (RAG)~\cite{lewis2020rag}
extends this knowledge by grounding responses in external sources.

\begin{figure}[t]
  \centering
  \includegraphics[width=\linewidth]{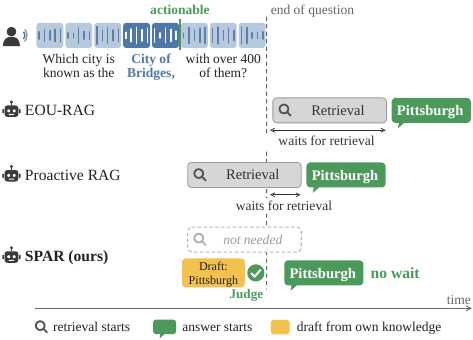}
  \caption{SPAR drafts and judges its own answer while the question is
  spoken, and answers without waiting for retrieval when the draft can be
  trusted.}
  \label{fig:overview}
\end{figure}

In a spoken exchange, RAG adds latency that can exceed the response time of
roughly 200--500~ms expected in natural human
turn-taking~\cite{stivers2009universals}. Recent systems hide part of this
latency by issuing queries from partial speech~\cite{streamrag} or by
speaking a lead-in while the search runs~\cite{moshirag,contextspanning}.
Yet once retrieval starts, the answer waits for its result, even when the
model could answer correctly from its parametric knowledge. LLMs can recall
factual knowledge stored in their
parameters~\cite{petroni2019lama,roberts2020knowledge}, and on questions
about popular entities, retrieval can even lower their
accuracy~\cite{popqa}. This knowledge is uneven: LLMs struggle with less
popular facts~\cite{popqa}, so a parametric answer cannot be trusted by
default.

Humans do not consult external sources for what they already know; they
look up only what they cannot recall. We bring this behavior to SpeechLLMs
by training them to assess their own knowledge before relying on retrieval.
We propose SPAR (Fig.~\ref{fig:overview}), a framework that fine-tunes a
streaming SpeechLLM for \textit{selective} and \textit{proactive} RAG, so
that retrieval \textit{complements} rather than replaces its parametric knowledge.
While the user is speaking, the model initiates retrieval as soon as the
partial question is specific enough (proactive). It then drafts an answer
and judges whether the draft can be trusted~\cite{kadavath2022know}, waiting
for the retrieved passages only when its own knowledge falls short
(selective). The verdict labels come from grading the base model's answers,
so the model learns where its knowledge ends. The model makes this decision
while it is still listening to the user. To our knowledge, SPAR is the first
method in which a SpeechLLM judges its own answer on partial speech to
decide whether to wait for retrieval.

We apply SPAR to a streaming-friendly 3B-parameter SpeechLLM
(Sec.~\ref{sec:model}). On two spoken QA datasets, SPAR matches the accuracy
of streaming baselines that always retrieve, proactively or at the end of
the question, and answers 19--34\% of questions without waiting for
retrieval. With 3~s of added search latency, it lowers mean time to first
token by 0.37--0.81~s relative to proactive retrieval and by 0.80--1.15~s
relative to retrieval at the end of the question.

\section{Related Work}
\label{sec:related}

\noindent\textbf{Speech RAG.}
Early speech RAG systems close the modality gap between spoken queries
and textual knowledge~\cite{wang2024reslm,chen2025wavrag,feng2025e2erag}, but
retrieve only after the utterance ends. Two recent systems hide retrieval
latency by overlapping it with the conversation. Stream RAG~\cite{streamrag}
issues tool queries from partial speech, at fixed intervals or, after
post-training, whenever the model predicts that a new query is needed. MoshiRAG~\cite{moshirag}
and Context Spanning~\cite{contextspanning} train full-duplex models to emit
a retrieval token at the start of the response and speak a lead-in until
the reference arrives. In all three, whether to retrieve does not depend on whether the model
already knows the answer: Stream RAG retrieves for every question, and the MoshiRAG trigger is
learned from knowledge-intensity labels in its training data. Once these
systems retrieve, the key content of the answer waits for the result. SPAR also retrieves
proactively, from the earliest speech prefix at which the question becomes
actionable, but lets the model answer without waiting for the retrieved passages when its draft can be trusted.

\noindent\textbf{Selective retrieval and delegation.}
In text, adaptive RAG decides whether to retrieve from token
uncertainty~\cite{jiang2023flare}, learned reflection
tokens~\cite{asai2024selfrag}, or elicited
self-knowledge~\cite{wang2023skr}, always on a complete query. In speech, two
concurrent works are closest to our selectivity. SALMONN-duo~\cite{yu2026salmonnduo}
trains a full-duplex front end to delegate questions to an LLM back end only
when they exceed its knowledge, and Local or Escalate~\cite{localescalate}
trains a probe on a frozen duplex model's hidden states, labeled by grading
its answers, to decide whether to escalate to a search-enabled expert.
Both decide at response onset, after the user has finished, and start the
back-end call only once the gate fires. SPAR reverses this order: retrieval
is already running when the model drafts an answer and judges it, so the
self-knowledge check does not delay the search, and the SpeechLLM itself
generates the verdict on a concrete draft, whereas both gates decide before
any answer is drafted.

\noindent\textbf{Self-knowledge in audio LLMs.}
LLMs can predict the correctness of their own answers~\cite{kadavath2022know},
and recent work extends this to audio LLMs for refusal~\cite{ma2025reliable}
and uncertainty estimation~\cite{kuan2026uncertainty}. SPAR uses this signal
for a different purpose: to decide, during a streaming utterance, whether to
wait for a retrieval it has already initiated.

\section{SPAR}
\label{sec:method}

SPAR is a framework that fine-tunes a streaming SpeechLLM for selective and proactive RAG.
While the user is still speaking, the model initiates retrieval as soon as
the partial question is actionable (\emph{proactivity}). With each query, it
also drafts an answer and judges it; the answer waits for the retrieved
passages only when the draft cannot be trusted (\emph{selectivity}). Both behaviors
are trained as next-token prediction on targets interleaved with the
incoming speech.

\subsection{Draft--Judge--Retrieve}
\label{sec:djr}
SPAR starts from a streaming SpeechLLM, SPAR-base in our experiments (Sec.~\ref{sec:model}).
Let $Q$ be the user's spoken question that arrives in $K$ non-overlapping chunks; $Q_{\le k}$ denotes the
first $k$ chunks in this streaming setting.
At each chunk $Q_k$, our model greedily decodes an output $y_k$ from $P(y_k \mid Q_{\le k}, y_{<k})$.
$y_k$ is either \wait{}, meaning the partial question is not yet actionable, or a \emph{commit},\par
\vspace{2pt}{\centering\footnotesize\texttt{<tool\_call>}\,$\tilde{S}_k$\,\texttt{</tool\_call>}\,%
\texttt{<draft>}\,$\tilde{A}_k$\,\texttt{</draft>}\,$\tilde{V}_k$,\par}\vspace{2pt}
\noindent in which the model writes a search query $\tilde{S}_k$ from the partial
question, drafts a short answer $\tilde{A}_k$ from its parametric knowledge,
and judges the draft with a verdict
\mbox{$\tilde{V}_k\in\{\texttt{True},\texttt{False}\}$}. We add dedicated tokens for the
missing markers, \wait{}, \texttt{<draft>} and \texttt{</draft>}; the
tool-call delimiters and the verdict tokens \texttt{True} and
\texttt{False} already exist in the vocabulary. The model judges a concrete draft rather than the bare
question. LLMs possess the ability to estimate whether their proposed
answers are correct~\cite{kadavath2022know}, and we observe the same ability
in SpeechLLMs: after fine-tuning, the verdict separates correct from
incorrect drafts with an AUROC of 0.83--0.88 (Sec.~\ref{sec:judge}). At inference, $\tilde{V}_k=\texttt{True}$ if
$P(\texttt{True})\ge\tau$, with $P$ renormalized over the two verdict
tokens; $\tau=0.5$ unless stated otherwise. With a lower $\tau$, more
drafts are accepted, so more questions are answered without waiting for retrieval, at
some cost in accuracy. A single trained model thus provides a range of
accuracy--latency operating points (Sec.~\ref{sec:frontier}). The query $\tilde{S}_k$ dispatches an asynchronous search call and gets a text response $R_k$ in return.
During inference, the model can make more than one commit in one question, and each commit supersedes the previous one. If the model has not committed by the last chunk, a commit is forced. At the end of the user turn, the answer $A$ is generated from the latest commit $c$,
\begin{equation}
  P(A \mid Q, y_{\le K}, \tilde{A}_c~\text{if}~\tilde{V}_c=\texttt{True}~\text{else}~R_c).
  \label{eq:answer}
\end{equation}
The model continues to process speech while the search runs, and only the answer waits for $R_c$ when the model judges its own knowledge insufficient. We call this model \textbf{DJR}.

Alternatively, the commit string can condition the query on the verdict. Specifically, we place the query string at the end of the commit string when $\tilde{V}_k=\texttt{False}$ and drop it altogether when $\tilde{V}_k=\texttt{True}$. During inference, this model dispatches retrieval only after a \texttt{False} verdict, so it decodes no query when it accepts its draft. This setup is equivalent to the model listening to the question, drafting an answer, and judging it directly, instead of first verbalizing the question as a search query. We call this model \textbf{DJR-Draft First}.

\subsection{Supervision}
\label{sec:supervision}
\noindent\textbf{Training targets.} We derive the per-chunk training targets for the DJR systems at word level using a text LLM. Given a written question, the LLM reads its prefix and judges if that prefix is actionable. Actionable prefixes are provided to SPAR-base to generate a draft answer from the corresponding audio prefix. The draft answer is rewritten by the LLM to a short answer $A_k$. $A_k$ is then given to the LLM to judge if it carries the same meaning as the ground truth answer, producing the judge verdict $V_k$. The LLM additionally writes $S_k$ given $Q_{\leq k}$. The training target $y^\star_k$ is $(S_k, A_k, V_k)$ for an actionable chunk and \wait{} otherwise. Finally, we use word timings from forced alignment to map the word-level targets to chunks. When consecutive commits carry the same query, only the last one is kept and the others become \wait{}.

For final answer supervision, we use the LLM to simulate a plausible retrieval response passage $R$ given the question and the gold answer.

\noindent\textbf{Objective.}
We minimize the cross-entropy of all model-written tokens,
\begin{equation}
\begin{split}
  \mathcal{L} = &-\sum_{k}\log P(y^\star_k \mid Q_{\le k}, y^\star_{<k})\\
  &-\log P(A^\star \mid Q, y^\star_{\le K}, R),
\end{split}
  \label{eq:loss}
\end{equation}
where $A^\star$ is the reference answer, and $R$ is replaced by the draft when the last verdict is \texttt{True}.

\section{Experimental Setup}
\label{sec:experiments}

\begin{table}[t]
  \centering
  \caption{SPAR training data. A question can have several commit
  points, counted here before commits with repeated queries are removed; ``True'' is the share of
  commit points whose sampled draft was judged correct.}
  \label{tab:data}
  \small
  \begin{tabular}{lrrr}
    \toprule
    Source & Questions & Commit points & True \\
    \midrule
    TriviaQA   & 24,168 & 46,172 & 37.9\% \\
    Wikipedia  & 15,651 & 34,901 & 24.9\% \\
    \midrule
    Total      & 39,819 & 81,073 & 32.3\% \\
    \bottomrule
  \end{tabular}
\end{table}

\begin{table*}[t]
  \centering
  \caption{Accuracy (EM), share of questions answered without waiting for
  retrieval (No retr.) and accuracy of those answers (Acc.), and mean TTFT
  with 0.5, 1 or 3~s added to each search. The cascades use the reference
  text or the Whisper transcript of the question for retrieval and QA.
  Bold: best EM and Acc.\ among the streaming SpeechLLMs.}
  \label{tab:main}
  \small
  \setlength{\tabcolsep}{4pt}
  \begin{tabular}{lcccccccccccc}
    \toprule
     & \multicolumn{6}{c}{TriviaQA} & \multicolumn{6}{c}{Wikipedia} \\
    \cmidrule(lr){2-7}\cmidrule(lr){8-13}
     & EM & \multicolumn{2}{c}{No retr.\ (\%)} & \multicolumn{3}{c}{TTFT (ms)} & EM & \multicolumn{2}{c}{No retr.\ (\%)} & \multicolumn{3}{c}{TTFT (ms)} \\
    \cmidrule(lr){3-4}\cmidrule(lr){5-7}\cmidrule(lr){9-10}\cmidrule(lr){11-13}
    System & (\%) & Share & Acc. & 0.5~s & 1~s & 3~s & (\%) & Share & Acc. & 0.5~s & 1~s & 3~s \\
    \midrule
    \multicolumn{13}{l}{\textbf{No retrieval}} \\
    SPAR-base        & 47.7 & 100 & 47.7 & 378 & 378 & 378 & 32.7 & 100 & 32.7 & 377 & 377 & 377 \\
    \midrule
    \multicolumn{13}{l}{\textbf{Non-streaming cascades with retrieval}} \\
    Ref.\ text + LLM & 75.7 & 0 & -- & 934 & 1434 & 3434 & 66.4 & 0 & -- & 943 & 1443 & 3443 \\
    Whisper + LLM    & 69.4 & 0 & -- & 1202 & 1702 & 3702 & 65.2 & 0 & -- & 1257 & 1757 & 3757 \\
    \midrule
    \multicolumn{13}{l}{\textbf{Streaming SpeechLLMs with retrieval}} \\
    EOU-RAG          & 64.0 & 0    & --   & 1161 & 1661 & 3661 & 58.6 & 0    & --   & 1220 & 1720 & 3720 \\
    Proactive RAG    & 62.8 & 0    & --   &  955 & 1395 & 3316 & 56.8 & 0    & --   &  957 & 1389 & 3289 \\
    DJR-Draft First  & 57.4 & 35.7 & 62.2 &  866 & 1166 & 2428 & 52.3 & 26.7 & 58.4 &  959 & 1294 & 2723 \\
    \textbf{DJR}     & \textbf{64.6} & 34.2 & \textbf{78.1} &  911 & 1221 & 2508 & \textbf{58.9} & 19.2 & \textbf{71.9} &  972 & 1349 & 2925 \\
    \midrule
    DJR$-$EOU-RAG    & $+0.6$ & & & $-250$ & $-440$ & $-1153$ & $+0.3$ & & & $-248$ & $-371$ & $-796$ \\
    DJR$-$Proactive  & $+1.8$ & & & $-44$ & $-174$ & $-808$ & $+2.1$ & & & $+16$ & $-40$ & $-365$ \\
    \bottomrule
  \end{tabular}
\end{table*}

\subsection{Base model}
\label{sec:model}

SPAR-base combines the \texttt{Qwen2.5-Omni-3B} thinker LLM~\cite{qwen25omni} with the Nemotron FastConformer encoder~\cite{nemotron}, which runs at 12.5~Hz and offers a 560-ms chunk size that suits our latency budget. A modality aligner of four dense layers with residual connections (4096 hidden dimensions, LayerNorm and GELU) maps the encoder output to the LLM input. We train it with the encoder and LLM frozen, using the BLSP behavioral alignment objective~\cite{blsp}, on 40k utterances: 22k \mbox{LibriHeavy}~\cite{libriheavy} utterances for continuation, 4k for transcription, and 14k synthesized spoken questions from TriviaQA, HotpotQA~\cite{hotpotqa}, and Wikipedia for QA. 

\subsection{Data}
\label{sec:data}

The SPAR training data consists of question-answer pairs from two sources. The questions come from the \texttt{rc.nocontext} training split of
TriviaQA~\cite{triviaqa} and from a Wikipedia corpus we construct. The Wikipedia corpus consists of paragraphs about entities in 12 topic categories, and we use an LLM to write one factoid question answerable from each. The LLM then rewrites every question as a conversational spoken query and produces word-level labels as described in Sec.~\ref{sec:supervision}. All LLMs for data generation and the LLM judge are \mbox{Qwen3.6-35B-A3B}~\cite{qwen3}. Table~\ref{tab:data} summarizes the SPAR training set. Each corpus has
300 development samples and 333 test samples.

For both the modality aligner and SPAR, we synthesize the spoken queries with XTTS~v2~\cite{xtts} at 24~kHz and downsample them to 16~kHz. The speaker pool comes from 40 LibriSpeech test-clean speakers~\cite{librispeech} and is shared across sources and splits. Utterances that Whisper large-v3-turbo~\cite{whisper} transcribes at over 17\% WER are discarded. We use the Montreal Forced
Aligner~\cite{mcauliffe2017mfa} to obtain word timings of each synthesized utterance.

\subsection{Retrieval}
\label{sec:retrieval}

We build a local retrieval system for inference. For the database, we split the December 2018 Wikipedia dump into 21M 100-word
passages~\cite{dpr}. We then use a standard BM25~\cite{bm25} ($k_1=0.9$, $b=0.4$) retriever implemented in Pyserini~\cite{pyserini} as the initial scorer. Finally, we use the \texttt{BAAI/bge-reranker-base} cross-encoder~\cite{cpack} to rerank the top 100 passages. The top three passages, truncated to 512 LLM tokens in total, form the response $R$. Because local search has small latency, we simulate real-world retrieval under different conditions by adding 0.5, 1 or 3~s to every search.

\subsection{Metrics}
\label{sec:metrics}

We use the judge exact match (EM) as the main accuracy metric for end-to-end QA quality. Given the question and the reference answer, the LLM judge grades the model answer as CORRECT or INCORRECT.
 To measure the quality of the learned judge verdict, we report the AUROC of $P(\texttt{True})$ and the F1 of the final verdict against the correctness of the last draft. Acc.\ is the EM of the answers given without waiting for retrieval. Differences are tested with 95\% paired bootstrap intervals over test questions (10,000 resamples).

The latency metric is the mean time from the end of the last spoken word to the first answer token (TTFT). It is measured on a virtual clock that advances with the compute of every model step on an RTX 4090 and with every search, including the added delay. All systems share one oracle endpointer, which ends the question 300~ms after the last
spoken word.

\subsection{Models}
\label{sec:models}

All streaming systems start from SPAR-base, are trained on the same
questions, and differ only in their targets. \textbf{DJR}
(draft--judge--retrieve) and its ablation \textbf{DJR-Draft First} are
described in Sec.~\ref{sec:djr}. \textbf{DJR prob} replaces
the DJR verdict with a threshold on the mean token log-probability of the
draft, set to match the no-retrieval share of DJR in
Table~\ref{tab:judge}. Two baselines always wait for retrieval.
\textbf{EOU-RAG}, like conventional speech RAG, emits \wait{} at every chunk
and a single query from the complete question once it ends.
\textbf{Proactive RAG}, in the spirit of Stream RAG~\cite{streamrag}, emits
only the query at every commit chunk, and its
answer waits for the last search. For reference, non-streaming cascades
search with the reference text or the Whisper large-v3 transcript of the
complete question and answer from it with the LLM of SPAR-base.

For each streaming system, we train the new token embeddings and rank-16
LoRA~\cite{lora} ($\alpha=32$) on all attention and MLP layers of the LLM,
with the encoder and modality aligner frozen, using AdamW (learning rate
$2\times10^{-4}$, batch size 16) for three epochs. Of the checkpoints saved every 1,200 steps, we keep the
earliest whose development EM is within 1 point of the best.

\section{Results}
\label{sec:results}

\subsection{End-to-end accuracy and latency}
\label{sec:accuracy}

Without retrieval, SPAR-base achieves 47.7\% and 32.7\% EM on TriviaQA and Wikipedia (Table~\ref{tab:main}).
EOU-RAG, always retrieving at the end of the utterance, raises EM to 64.0\% and 58.6\% at the expense of about 1.3~s more TTFT than SPAR-base at 1~s retrieval latency.
Proactive RAG stays within 2 points of the EM of EOU-RAG and cuts TTFT by 266 and 331~ms at 1~s retrieval latency. This indicates that commit supervision on partial speech trains the model to make early calls without a substantial loss of accuracy.

DJR, in addition to making proactive commits, answers from its draft without waiting for retrieval on 34.2\% and 19.2\% of questions on the two datasets. It achieves the highest EM among the streaming systems, 64.6\% on TriviaQA and 58.9\% on Wikipedia, although its differences from EOU-RAG and Proactive RAG are not statistically significant. On the questions it answers without waiting, 78.1\% and 71.9\% of its answers are correct, compared with 78.1\% and 73.4\% for EOU-RAG, which retrieves for the same questions. Relative to EOU-RAG, DJR cuts TTFT by 440~ms and 371~ms at 1~s retrieval latency and by 1153~ms and 796~ms at 3~s. Relative to Proactive RAG, it saves an additional 808~ms and 365~ms at 3~s; at 1~s, it saves 174~ms on TriviaQA, while the two systems have similar TTFT on Wikipedia.

DJR-Draft First answers as many questions without waiting as DJR on TriviaQA and more on Wikipedia, and its TTFT is 13--202~ms lower. This small gain comes from skipping the query on accepted drafts, which saves time only near the end of the question, since a commit otherwise fits within one 560-ms chunk. In exchange, a smaller share of these answers is correct, and its EM is significantly lower, by 7.2 and 6.6 points. Overall, DJR is significantly faster than EOU-RAG at all added delays and maintains its accuracy. DJR trails the Whisper cascade by 4.8 and 6.3 points; recent studies report similar gaps for speech-input LLMs~\cite{feng2025e2erag,xiang2025understanding,cui2026minimizing}.

\subsection{Verdict quality}
\label{sec:judge}

\begin{table}[t]
  \centering
  \caption{Verdict quality (TriviaQA\,/\,Wikipedia). 
  }
  \label{tab:judge}
  \footnotesize
  \setlength{\tabcolsep}{2pt}
  \begin{tabular}{lcccc}
    \toprule
    Decision & AUROC & F1 & Acc.\ (\%) & EM (\%) \\
    \midrule
    DJR prob    & .715\,/\,.670 & .545\,/\,.418 & 56.6\,/\,47.5 & 59.2\,/\,55.3 \\
    DJR-Draft First  & .864\,/\,.848 & .685\,/\,.643 & 62.2\,/\,58.4 & 57.4\,/\,52.3 \\
    DJR verdict      & .875\,/\,.829 & .740\,/\,.614 & 78.1\,/\,71.9 & 64.6\,/\,58.9 \\
    \bottomrule
  \end{tabular}
\end{table}

In Table~\ref{tab:judge}, DJR verdict improves AUROC over DJR prob by 0.16 and F1 by about 0.20 on both datasets, and the answers it accepts are 21.5 and 24.4 points more accurate, which yields 5.4 and 3.6 points higher EM, significant only on TriviaQA. We attribute the gain to direct supervision: the verdict is trained on draft correctness, whereas the draft probability reflects confidence in tokens, not in the answer. DJR-Draft First has an AUROC similar to that of DJR, but its drafts are correct less often. Graded against the reference answer, the draft in its last commit is correct on 29.1\% of TriviaQA and 24.6\% of Wikipedia test questions, compared with 36.3\% and 26.7\% for DJR. As a result, its answers given without waiting are 15.9 and 13.5 points less accurate. We hypothesize that this gap comes from the order of the commit. Writing the query first makes the model verbalize the spoken question as text, so the draft and verdict that follow rest on a textual form of the question, the setting in which LLMs answer and judge best. In preliminary experiments, judging directly from speech was similarly less robust.

\subsection{Accuracy--latency trade-off}
\label{sec:frontier}

\begin{figure}[t]
  \centering
  \includegraphics[width=\linewidth]{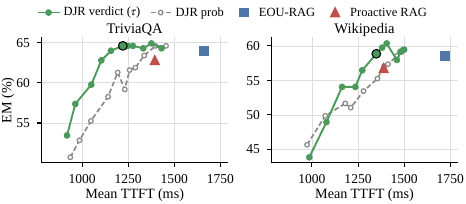}
  \caption{EM against mean TTFT with 1~s of added search latency across decision thresholds. Highlighted: DJR at $\tau=0.5$.}
  \label{fig:frontier}
\end{figure}

Fig.~\ref{fig:frontier} shows the accuracy--latency trade-off for $\tau$ from 0.05 to 0.95, with the DJR prob threshold matched to the no-retrieval share of DJR at each $\tau$. EM rises until $\tau=0.5$ and then stays within 1.5 points, so higher thresholds add latency with little change in accuracy. At an equal share of questions answered without waiting, the estimated EM of DJR verdict is about 3 to 5 points above DJR prob on TriviaQA for shares of 25--60\%, and about 2 to 4 points on Wikipedia for shares of 10--40\%. The two curves meet when few drafts are accepted, and on Wikipedia DJR prob is slightly ahead when more than half are.

\section{Conclusion}
\label{sec:conclusion}

We presented SPAR, a selective and proactive RAG framework for streaming SpeechLLMs. Its training objective, Draft--Judge--Retrieve (DJR), teaches the model to issue a search query while the user is speaking, draft an answer, and wait for retrieval only when it judges that the draft cannot be trusted. On two spoken QA datasets, DJR maintains the accuracy of streaming baselines that always retrieve and answers 19--34\% of questions without waiting. With 3~s of added search latency, it reduces mean TTFT by 0.80--1.15~s relative to retrieval at the end of the question and by 0.37--0.81~s relative to proactive retrieval. The learned verdict selects drafts more accurately than their token probability, and its threshold adjusts the accuracy--latency trade-off without retraining. Our experiments are limited to synthesized speech and single-hop questions; in the future, we will study recorded speech, multiple tool calls, and multi-hop QA.

\ifcameraready
\section{Acknowledgments}
We thank Kristin Bailey for making this research possible through her
generous donation of hardware and Tyler Vuong for discussion and feedback on this research.
\fi

\section{Generative AI Use Disclosure}
Generative AI tools were used to assist with writing and editing this
paper and with developing code. The authors reviewed and verified all of
the work and take full responsibility for its content.

\bibliographystyle{IEEEtran_nourl}
\bibliography{mybib_rev}

\end{document}